\documentclass[sigconf, nonacm]{acmart}
\usepackage{multirow}
\AtBeginDocument{%
  }

\setcopyright{cc} 
\setcctype[4.0]{by}
\copyrightyear{2027}

\begin{document}
\title{Federated Learning vs TabPFN: Does Data Federation Still Add Value for Rare Clinical Outcomes?}

\author{Piter Nicolaas}
\affiliation{%
  \institution{University of Amsterdam}
  \city{Amsterdam}
  \country{the Netherlands}
}
\email{pj@nicolaas.org}

\author{Naman Goel}
\affiliation{%
  \department{Department of Computer Science}
  \institution{University of Oxford}
  \city{Oxford}
  \country{United Kingdom}}
\email{naman.goel@cs.ox.ac.uk}

\begin{abstract}
In federated learning, individual sites (such as hospitals) that each hold some data, can collaborate with one another to train a model on the data from all collaborating sites. However, federations may be costly to set up, involve residual privacy risks, and prior work also shows that not all sites may benefit from them. Recent developments in tabular foundation models such as TabPFN promise strong performance on small datasets. These foundation models are pre-trained on a massive number of synthetic datasets, and make predictions using in-context learning on real data examples provided at inference time.
In this paper, we ask: \textit{to what extent can hospitals using TabPFN on their own data alone achieve the performance that federated classical models would achieve?}

We report the results from a systematic empirical study investigating this question. 
We compare local TabPFN with local and federated classical models (logistic regression and XGBoost) on four clinical datasets.
To mimic rare diseases, we artificially reduce disease prevalence to multiple rarity levels. 
Despite TabPFN's strong performance, we find that it does not match federated learning performance in settings where federation provides significant improvement over local models.
In our experiments, TabPFN tends to handle low prevalence better than classical models, but federation becomes increasingly beneficial as positive cases become rarer.
These results emphasize that data federations remain important infrastructures to invest in, providing additional data where advanced models alone are not sufficient.
\end{abstract}

\ccsdesc[500]{Computing methodologies~Supervised learning}
\ccsdesc[500]{Security and privacy}

\keywords{Tabular Foundation Models, Federated Learning, Clinical Data}

\maketitle

\section{Introduction}\label{sec:intro}
Federated learning has emerged as a promising technique in settings where data is not held by a single party, and data sharing is not feasible due to privacy or logistical concerns \cite{mcmahan_communication-efficient_2023,rieke_future_2020,li2020review}. Federated learning also has potential in the context of rare disease research, helping to increase the amount of data available for model training. However, prior work shows that federated learning does not necessarily benefit all sites \cite{yu2020salvaging}.
Additionally, in settings where privacy is of utmost concern, federated learning still poses residual privacy risks \cite{kairouz2021advances,zhao2024federated}.
This is particularly relevant in clinical settings, where individual hospitals hold small amounts of data, and legislations may introduce various privacy requirements \cite{rieke_future_2020}, and low prevalence disease data may be associated with more privacy concerns~\cite{suwer2026privacy}.

The introduction of tabular foundation models, such as the Tabular Prior-Fitted Network (TabPFN)\cite{hollmann_tabpfn_2025,hollmanntabpfn2023}, has created much optimism about improving predictive performance in settings where training datasets are small.
TabPFN is a transformer-based model pre-trained on large amounts of synthetic data created using structural causal models. 
Given additional data points about the target domain, TabPFN makes use of in-context learning to make predictions, without the need for training a model from scratch.

Recent literature has intensively evaluated TabPFN\cite{grinsztajn2026tabpfn,erickson2026tabarena}, including on clinical \cite{wu_systematic_2026} and small \cite{ye_evaluating_2026} datasets, often establishing stronger performance compared to classical models.
However, TabPFN's performance relative to federated learning has not been thoroughly studied, especially at low prevalence levels which is particularly relevant for rare diseases~\cite{suwer2026privacy}. We conduct a systematic evaluation of TabPFN's performance on local data compared to classical models (logistic regression and XGBoost) in a federated setting. 
Here, we consider various clinical datasets under different prevalence levels and dataset sizes.
Our results provide useful insights about the relative strengths and weaknesses of TabPFN compared to federated learning.
Additionally, our results give an overview of the performance of TabPFN on low-prevalence clinical data. Our code and data are available at \url{https://github.com/piternicolaas/TabPFN-v-FL/} to enable reproducibility and further research.

\section{Related Work}
\subsection{Federated Learning}
Federated learning aims to address privacy- and data governance concerns that are particularly relevant in data-driven healthcare \cite{rieke_future_2020}.
Instead of combining data from different hospitals or jurisdictions to train a classifier, model parameter- or gradient updates are shared between participants to train the model~\cite{mcmahan_communication-efficient_2023}.
Federated learning approaches have been demonstrated in various clinical contexts, from medical imaging to tabular data \cite{li2020review}.
But at the same time, federated learning may suffer when sites do not have sufficient data to train local models before aggregation \cite{kamp2023federated}, or client drift hurts performance, especially in non-IID settings.
Similarly, prior work shows that not all sites necessarily benefit from federation \cite{yu2020salvaging}.
Although solutions have been proposed for these issues \cite{yu2020salvaging,kamp2023federated}, federation still often involves a performance cost compared to centralised model training on full datasets, and ensuring high performance while guaranteeing privacy remains challenging \cite{kairouz2021advances}. In addition, setting up a federation comes with substantial organisational and logistical overhead.

Given these strengths, complexities, and weaknesses, it is natural to ask whether new advancements in machine learning can potentially achieve stronger local model performance from little data, comparable to that obtained by federated classical models, avoiding the overhead and privacy concerns altogether. 

\subsection{TabPFN}
Tabular foundation models such as TabPFN are pre-trained models for predictions on tabular data. TabPFN is pre-trained on millions of synthetic datasets generated using structural causal models (SCMs)~\cite{hollmann_tabpfn_2025,hollmanntabpfn2023}.
Instead of capturing dataset-specific patterns as in regular supervised learning, TabPFN captures complex causal- and feature correlation patterns, enabling it to perform state-of-the-art classification using only a handful of in-context datapoints specific to the task at hand \cite{hollmann_tabpfn_2025}.

Previous work on TabPFN has demonstrated strong accuracy results on a wide range of tabular benchmarks \cite{erickson2026tabarena,grinsztajn2026tabpfn}, combined with fast inference times.
Due to extensive pretraining, one of the main observed advantages of TabPFN is its performance on small datasets \cite{hollmann_tabpfn_2025}, which has also received attention in clinical contexts \cite{ye_evaluating_2026, wu_systematic_2026}.
This also means that little to no fine-tuning is needed, making it an accessible method.
Although these findings show strong potential for TabPFN in clinical settings, further evaluation of TabPFN on low-prevalence clinical outcomes is still missing, which is particularly important in rare diseases.
Further, the context of clinical data distributed across different hospitals is a common realistic setting in clinical machine learning, where federated learning may benefit from multiple data sources and thus, provide a competitive baseline to compare TabPFN with.

In this paper, we address the following two research questions:
\begin{enumerate}
    \item Can hospitals using TabPFN on their local data achieve what federated classical models would achieve?
    \item How does TabPFN performance relative to federated learning change as outcome prevalence decreases?
\end{enumerate}

\section{Methods}
\paragraph{Datasets} 
We use four tabular clinical datasets (\autoref{tab:sites}): Heart Disease (740 samples, 13 features, 4 sites) \cite{heart_disease_45}, TCGA-BRCA (1088, 14, 6) \cite{BRCA_2018}, Thyroid (3772, 27, 5) \cite{thyroid_disease_102}, and Pima Indians Diabetes Database (768, 8, 1) \cite{openml_diabetes_37,smith1988adap}.
The TCGA-BRCA task is made binary by dropping patients censored within three years, and setting death within three years as the target variable.
This leaves 505 samples across 6 sites.
The Pima Diabetes set is split into simulated sites using a stratified Dirichlet split ($\alpha=1.0$). Sites are re-split in each repeat, to avoid artificial site bias.
Categorical features are one-hot encoded for LR and XGBoost, and features are standardised for LR.
\paragraph{Models} 
We evaluate TabPFN and two classical models and their federated counterparts using identical parameters:
\textit{Logistic Regression (LR)} with L2 regularisation, using FedAvg for the federated setting; \textit{eXtreme Gradient Boosting (XGBoost)} with maximum depth 6, using histogram-based training for the federated setting; and \textit{TabPFN} with in-context learning. Further implementation details can be found in the code repository link shared in Section~\ref{sec:intro}.

\begin{table}[ht]
    \centering
        \begin{tabular}{lccc}
    \toprule
     & Size & Outcome Count & Prevalence (\%) \\
    \midrule
    \multicolumn{4}{l}{\textbf{Heart Disease}} \\
        \quad Cleveland & 303 & 139 & 45.9 \\
        \quad Hungary & 261 & 98 & 37.5 \\
        \quad VA Long Beach & 130 & 101 & 77.7 \\
        \quad Switzerland & 46 & 45 & 97.8 \\
    \multicolumn{4}{l}{\textbf{TCGA-BRCA}} \\
        \quad USA Northeast & 192 & 21 & 10.9 \\
        \quad USA South & 93 & 14 & 15.1 \\
        \quad USA West & 84 & 15 & 17.9 \\
        \quad USA Midwest & 104 & 10 & 9.6 \\
        \quad Europe & 28 & 7 & 25.0 \\
        \quad Canada & 4 & 2 & 50.0 \\
    \multicolumn{4}{l}{\textbf{Thyroid}} \\
        \quad STMW & 112 & 0 & 0.0 \\
        \quad SVHC & 386 & 9 & 2.3 \\
        \quad SVHD & 39 & 3 & 7.7 \\
        \quad SVI & 1034 & 186 & 18.0 \\
        \quad other & 2201 & 33 & 1.5 \\
    \multicolumn{4}{l}{\textbf{Pima Diabetes}} \\
        \quad Before split & 768 & 268 & 34.9 \\
    \bottomrule
    \end{tabular}
    \caption{Site size, outcome count, and prevalence by dataset.}
    \label{tab:sites}
    \vspace{-0.5cm}
\end{table}

\subsection{Experimental Setup}
To determine whether TabPFN on local data achieves similar performance to federated learning, we evaluate both models on the same folds using the same random seeds. 
Due to the high imbalance in low-prevalence datasets, we report the mean area under the receiver operating characteristic curve (AUC) instead of accuracy.
To determine the relative performance by TabPFN and federated models on low-prevalence datasets, we evaluate the performance of each model at three rarity levels: 2\%, 10\%, and natural prevalence. 
Disease prevalence in training sets is reduced by removing positive cases until the target rarity is reached. 
Sites with a natural prevalence lower than the target are deemed ineligible and not included in the prevalence-adjusted experiments.
Prevalence in test sets is not affected.
For evaluation of local models, we split individual sites using an 80/20 train/test split in a stratified five-fold cross-validation setting.
Sites with less than five disease cases at natural rarity are excluded as local sites, but retained as federation partners.
For evaluation of federated models, we evaluate one focal site at a time, while using the other sites as federation partners.
The focal site is split into a train- and test set using the same cross-validation protocol as local evaluation.
Since individual sites are small, we adapt \cite{bouckaert_evaluating_2004} and report ten repetitions of five-fold cross-validation instead of ten folds to ensure sufficient positive cases in each fold.
Accordingly, we compute 95\% confidence intervals using a Nadeau-Bengio corrected resampled t-test \cite{nadeau_inference_2003}.
Pairwise differences are computed per fold and repeat before reporting mean scores.

\section{Results and Discussion}
\begin{table}
    \centering
    \begin{tabular}{llrrrrr}
\toprule
Dataset & Rarity & LR & LR-Fed & XGB & XGB-Fed & TabPFN \\
\midrule
\multirow{3}{*}{BRCA}
 & natural & \shortstack[r]{0.684\\{\tiny $\pm$0.077}} & \shortstack[r]{\textbf{0.736}\\{\tiny $\pm$0.076}} & \shortstack[r]{0.592\\{\tiny $\pm$0.080}} & \shortstack[r]{0.661\\{\tiny $\pm$0.074}} & \shortstack[r]{0.680\\{\tiny $\pm$0.064}} \\
 & 10\% & \shortstack[r]{0.692\\{\tiny $\pm$0.096}} & \shortstack[r]{\textbf{0.729}\\{\tiny $\pm$0.090}} & \shortstack[r]{0.619\\{\tiny $\pm$0.093}} & \shortstack[r]{0.664\\{\tiny $\pm$0.096}} & \shortstack[r]{0.718\\{\tiny $\pm$0.075}} \\
 & 2\% & \shortstack[r]{0.602\\{\tiny $\pm$0.107}} & \shortstack[r]{0.632\\{\tiny $\pm$0.084}} & \shortstack[r]{0.545\\{\tiny $\pm$0.097}} & \shortstack[r]{0.595\\{\tiny $\pm$0.089}} & \shortstack[r]{\textbf{0.633}\\{\tiny $\pm$0.088}} \\
\cmidrule(l){1-7}
\multirow{3}{*}{Heart}
 & natural & \shortstack[r]{0.839\\{\tiny $\pm$0.029}} & \shortstack[r]{\textbf{0.852}\\{\tiny $\pm$0.032}} & \shortstack[r]{0.780\\{\tiny $\pm$0.032}} & \shortstack[r]{0.803\\{\tiny $\pm$0.035}} & \shortstack[r]{0.848\\{\tiny $\pm$0.031}} \\
 & 10\% & \shortstack[r]{0.823\\{\tiny $\pm$0.040}} & \shortstack[r]{\textbf{0.839}\\{\tiny $\pm$0.036}} & \shortstack[r]{0.756\\{\tiny $\pm$0.038}} & \shortstack[r]{0.775\\{\tiny $\pm$0.034}} & \shortstack[r]{0.815\\{\tiny $\pm$0.041}} \\
 & 2\% & \shortstack[r]{0.779\\{\tiny $\pm$0.041}} & \shortstack[r]{\textbf{0.805}\\{\tiny $\pm$0.045}} & \shortstack[r]{0.720\\{\tiny $\pm$0.053}} & \shortstack[r]{0.726\\{\tiny $\pm$0.048}} & \shortstack[r]{0.775\\{\tiny $\pm$0.036}} \\
\cmidrule(l){1-7}
\multirow{3}{*}{Pima}
 & natural & \shortstack[r]{0.800\\{\tiny $\pm$0.053}} & \shortstack[r]{\textbf{0.829}\\{\tiny $\pm$0.055}} & \shortstack[r]{0.753\\{\tiny $\pm$0.051}} & \shortstack[r]{0.795\\{\tiny $\pm$0.040}} & \shortstack[r]{0.816\\{\tiny $\pm$0.042}} \\
 & 10\% & \shortstack[r]{0.766\\{\tiny $\pm$0.066}} & \shortstack[r]{\textbf{0.811}\\{\tiny $\pm$0.049}} & \shortstack[r]{0.708\\{\tiny $\pm$0.063}} & \shortstack[r]{0.765\\{\tiny $\pm$0.055}} & \shortstack[r]{0.777\\{\tiny $\pm$0.053}} \\
 & 2\% & \shortstack[r]{0.711\\{\tiny $\pm$0.078}} & \shortstack[r]{\textbf{0.776}\\{\tiny $\pm$0.058}} & \shortstack[r]{0.687\\{\tiny $\pm$0.075}} & \shortstack[r]{0.731\\{\tiny $\pm$0.061}} & \shortstack[r]{0.756\\{\tiny $\pm$0.053}} \\
\cmidrule(l){1-7}
\multirow{2}{*}{Thyroid}
 & natural & \shortstack[r]{0.929\\{\tiny $\pm$0.035}} & \shortstack[r]{0.929\\{\tiny $\pm$0.030}} & \shortstack[r]{0.982\\{\tiny $\pm$0.023}} & \shortstack[r]{\textbf{0.993}\\{\tiny $\pm$0.005}} & \shortstack[r]{\textbf{0.993}\\{\tiny $\pm$0.008}} \\
 & 2\% & \shortstack[r]{0.933\\{\tiny $\pm$0.024}} & \shortstack[r]{0.920\\{\tiny $\pm$0.019}} & \shortstack[r]{0.965\\{\tiny $\pm$0.026}} & \shortstack[r]{0.989\\{\tiny $\pm$0.007}} & \shortstack[r]{\textbf{0.992}\\{\tiny $\pm$0.006}} \\
\bottomrule
\end{tabular}
    \caption{Pooled mean AUC, size-weighted across sites within each repeat and fold. Thyroid at 10\% has no pooled results as only one site is eligible. Bold: best score in the row.}
    \label{tab:auroc_pooled}
    \vspace{-0.5cm}
\end{table}

\begin{table}
    \centering
    \centering\footnotesize\setlength{\tabcolsep}{6pt}
\begin{tabular}{llrrrrr}
\toprule
Dataset & Site & LR & LR-Fed & XGB & XGB-Fed & TabPFN \\
\midrule
\multicolumn{7}{c}{\textbf{Rarity: natural}} \\
\midrule
\multirow{4}{*}{BRCA}
 & USA Midwest & \shortstack[r]{0.604\\{\tiny $\pm$0.172}} & \shortstack[r]{\textbf{0.738}\\{\tiny $\pm$0.148}} & \shortstack[r]{0.424\\{\tiny $\pm$0.185}} & \shortstack[r]{0.544\\{\tiny $\pm$0.195}} & \shortstack[r]{0.512\\{\tiny $\pm$0.141}} \\
 & USA Northeast & \shortstack[r]{0.700\\{\tiny $\pm$0.126}} & \shortstack[r]{0.710\\{\tiny $\pm$0.123}} & \shortstack[r]{0.651\\{\tiny $\pm$0.102}} & \shortstack[r]{0.690\\{\tiny $\pm$0.125}} & \shortstack[r]{\textbf{0.761}\\{\tiny $\pm$0.079}} \\
 & USA South & \shortstack[r]{0.739\\{\tiny $\pm$0.139}} & \shortstack[r]{\textbf{0.782}\\{\tiny $\pm$0.180}} & \shortstack[r]{0.732\\{\tiny $\pm$0.161}} & \shortstack[r]{0.712\\{\tiny $\pm$0.163}} & \shortstack[r]{0.769\\{\tiny $\pm$0.142}} \\
 & USA West & \shortstack[r]{0.686\\{\tiny $\pm$0.176}} & \shortstack[r]{\textbf{0.744}\\{\tiny $\pm$0.164}} & \shortstack[r]{0.508\\{\tiny $\pm$0.195}} & \shortstack[r]{0.682\\{\tiny $\pm$0.150}} & \shortstack[r]{0.605\\{\tiny $\pm$0.189}} \\
\cmidrule(l){1-7}
\multirow{3}{*}{Heart}
 & Cleveland & \shortstack[r]{\textbf{0.878}\\{\tiny $\pm$0.041}} & \shortstack[r]{0.877\\{\tiny $\pm$0.042}} & \shortstack[r]{0.830\\{\tiny $\pm$0.043}} & \shortstack[r]{0.830\\{\tiny $\pm$0.048}} & \shortstack[r]{0.876\\{\tiny $\pm$0.043}} \\
 & Hungary & \shortstack[r]{\textbf{0.895}\\{\tiny $\pm$0.034}} & \shortstack[r]{0.885\\{\tiny $\pm$0.039}} & \shortstack[r]{0.836\\{\tiny $\pm$0.036}} & \shortstack[r]{0.843\\{\tiny $\pm$0.046}} & \shortstack[r]{0.891\\{\tiny $\pm$0.035}} \\
 & VA Long Beach & \shortstack[r]{0.637\\{\tiny $\pm$0.113}} & \shortstack[r]{\textbf{0.727}\\{\tiny $\pm$0.126}} & \shortstack[r]{0.552\\{\tiny $\pm$0.134}} & \shortstack[r]{0.659\\{\tiny $\pm$0.151}} & \shortstack[r]{0.694\\{\tiny $\pm$0.116}} \\
\cmidrule(l){1-7}
\multirow{3}{*}{Thyroid}
 & SVHC & \shortstack[r]{0.996\\{\tiny $\pm$0.008}} & \shortstack[r]{0.995\\{\tiny $\pm$0.009}} & \shortstack[r]{\textbf{1.000}\\{\tiny $\pm$0.000}} & \shortstack[r]{\textbf{1.000}\\{\tiny $\pm$0.000}} & \shortstack[r]{\textbf{1.000}\\{\tiny $\pm$0.000}} \\
 & SVI & \shortstack[r]{0.932\\{\tiny $\pm$0.026}} & \shortstack[r]{0.912\\{\tiny $\pm$0.025}} & \shortstack[r]{0.995\\{\tiny $\pm$0.005}} & \shortstack[r]{0.994\\{\tiny $\pm$0.008}} & \shortstack[r]{\textbf{0.998}\\{\tiny $\pm$0.002}} \\
 & other & \shortstack[r]{0.916\\{\tiny $\pm$0.056}} & \shortstack[r]{0.926\\{\tiny $\pm$0.047}} & \shortstack[r]{0.973\\{\tiny $\pm$0.039}} & \shortstack[r]{\textbf{0.992}\\{\tiny $\pm$0.007}} & \shortstack[r]{0.990\\{\tiny $\pm$0.013}} \\
\midrule
\multicolumn{7}{c}{\textbf{Rarity: 10\%}} \\
\midrule
\multirow{3}{*}{BRCA}
 & USA Northeast & \shortstack[r]{0.688\\{\tiny $\pm$0.130}} & \shortstack[r]{0.700\\{\tiny $\pm$0.124}} & \shortstack[r]{0.633\\{\tiny $\pm$0.114}} & \shortstack[r]{0.669\\{\tiny $\pm$0.141}} & \shortstack[r]{\textbf{0.762}\\{\tiny $\pm$0.079}} \\
 & USA South & \shortstack[r]{0.740\\{\tiny $\pm$0.162}} & \shortstack[r]{\textbf{0.786}\\{\tiny $\pm$0.175}} & \shortstack[r]{0.666\\{\tiny $\pm$0.179}} & \shortstack[r]{0.679\\{\tiny $\pm$0.194}} & \shortstack[r]{0.733\\{\tiny $\pm$0.167}} \\
 & USA West & \shortstack[r]{0.648\\{\tiny $\pm$0.171}} & \shortstack[r]{\textbf{0.730}\\{\tiny $\pm$0.169}} & \shortstack[r]{0.538\\{\tiny $\pm$0.184}} & \shortstack[r]{0.639\\{\tiny $\pm$0.199}} & \shortstack[r]{0.599\\{\tiny $\pm$0.168}} \\
\cmidrule(l){1-7}
\multirow{3}{*}{Heart}
 & Cleveland & \shortstack[r]{0.862\\{\tiny $\pm$0.044}} & \shortstack[r]{\textbf{0.863}\\{\tiny $\pm$0.048}} & \shortstack[r]{0.796\\{\tiny $\pm$0.062}} & \shortstack[r]{0.793\\{\tiny $\pm$0.057}} & \shortstack[r]{0.851\\{\tiny $\pm$0.045}} \\
 & Hungary & \shortstack[r]{\textbf{0.885}\\{\tiny $\pm$0.033}} & \shortstack[r]{0.878\\{\tiny $\pm$0.041}} & \shortstack[r]{0.826\\{\tiny $\pm$0.052}} & \shortstack[r]{0.828\\{\tiny $\pm$0.056}} & \shortstack[r]{\textbf{0.885}\\{\tiny $\pm$0.037}} \\
 & VA Long Beach & \shortstack[r]{0.609\\{\tiny $\pm$0.161}} & \shortstack[r]{\textbf{0.707}\\{\tiny $\pm$0.130}} & \shortstack[r]{0.521\\{\tiny $\pm$0.154}} & \shortstack[r]{0.627\\{\tiny $\pm$0.139}} & \shortstack[r]{0.588\\{\tiny $\pm$0.157}} \\
\cmidrule(l){1-7}
\multirow{1}{*}{Thyroid}
 & SVI & \shortstack[r]{0.928\\{\tiny $\pm$0.027}} & \shortstack[r]{0.907\\{\tiny $\pm$0.026}} & \shortstack[r]{0.989\\{\tiny $\pm$0.011}} & \shortstack[r]{0.992\\{\tiny $\pm$0.008}} & \shortstack[r]{\textbf{0.997}\\{\tiny $\pm$0.003}} \\
\midrule
\multicolumn{7}{c}{\textbf{Rarity: 2\%}} \\
\midrule
\multirow{4}{*}{BRCA}
 & USA Midwest & \shortstack[r]{0.587\\{\tiny $\pm$0.199}} & \shortstack[r]{\textbf{0.619}\\{\tiny $\pm$0.184}} & \shortstack[r]{0.494\\{\tiny $\pm$0.225}} & \shortstack[r]{0.556\\{\tiny $\pm$0.208}} & \shortstack[r]{0.442\\{\tiny $\pm$0.182}} \\
 & USA Northeast & \shortstack[r]{0.598\\{\tiny $\pm$0.148}} & \shortstack[r]{0.602\\{\tiny $\pm$0.160}} & \shortstack[r]{0.610\\{\tiny $\pm$0.160}} & \shortstack[r]{0.614\\{\tiny $\pm$0.165}} & \shortstack[r]{\textbf{0.742}\\{\tiny $\pm$0.112}} \\
 & USA South & \shortstack[r]{0.633\\{\tiny $\pm$0.216}} & \shortstack[r]{0.653\\{\tiny $\pm$0.170}} & \shortstack[r]{0.476\\{\tiny $\pm$0.184}} & \shortstack[r]{0.596\\{\tiny $\pm$0.219}} & \shortstack[r]{\textbf{0.657}\\{\tiny $\pm$0.185}} \\
 & USA West & \shortstack[r]{0.595\\{\tiny $\pm$0.192}} & \shortstack[r]{\textbf{0.691}\\{\tiny $\pm$0.166}} & \shortstack[r]{0.537\\{\tiny $\pm$0.199}} & \shortstack[r]{0.600\\{\tiny $\pm$0.166}} & \shortstack[r]{0.592\\{\tiny $\pm$0.192}} \\
\cmidrule(l){1-7}
\multirow{3}{*}{Heart}
 & Cleveland & \shortstack[r]{0.813\\{\tiny $\pm$0.063}} & \shortstack[r]{\textbf{0.825}\\{\tiny $\pm$0.055}} & \shortstack[r]{0.765\\{\tiny $\pm$0.082}} & \shortstack[r]{0.744\\{\tiny $\pm$0.061}} & \shortstack[r]{0.809\\{\tiny $\pm$0.061}} \\
 & Hungary & \shortstack[r]{0.839\\{\tiny $\pm$0.067}} & \shortstack[r]{0.841\\{\tiny $\pm$0.071}} & \shortstack[r]{0.779\\{\tiny $\pm$0.080}} & \shortstack[r]{0.776\\{\tiny $\pm$0.081}} & \shortstack[r]{\textbf{0.851}\\{\tiny $\pm$0.058}} \\
 & VA Long Beach & \shortstack[r]{0.580\\{\tiny $\pm$0.153}} & \shortstack[r]{\textbf{0.687}\\{\tiny $\pm$0.136}} & \shortstack[r]{0.497\\{\tiny $\pm$0.137}} & \shortstack[r]{0.580\\{\tiny $\pm$0.135}} & \shortstack[r]{0.544\\{\tiny $\pm$0.117}} \\
\cmidrule(l){1-7}
\multirow{2}{*}{Thyroid}
 & SVHC & \shortstack[r]{0.995\\{\tiny $\pm$0.010}} & \shortstack[r]{0.989\\{\tiny $\pm$0.015}} & \shortstack[r]{\textbf{1.000}\\{\tiny $\pm$0.000}} & \shortstack[r]{\textbf{1.000}\\{\tiny $\pm$0.001}} & \shortstack[r]{\textbf{1.000}\\{\tiny $\pm$0.000}} \\
 & SVI & \shortstack[r]{0.909\\{\tiny $\pm$0.032}} & \shortstack[r]{0.894\\{\tiny $\pm$0.026}} & \shortstack[r]{0.952\\{\tiny $\pm$0.036}} & \shortstack[r]{0.985\\{\tiny $\pm$0.009}} & \shortstack[r]{\textbf{0.989}\\{\tiny $\pm$0.008}} \\
\bottomrule
\end{tabular}

    \caption{Per-site mean AUC. Bold: best score in the row.}
    \label{tab:auroc_all}
    \vspace{-0.5cm}
\end{table}

\paragraph{\textbf{Pooled results across sites:}} \autoref{tab:auroc_pooled} displays mean AUC scores pooled across sites for each model on each dataset.
At the pooled level, TabPFN is competitive with local models at natural prevalence, and sometimes with federated models as well.
Overall, TabPFN achieves similar results to the best performing local classical model.
At natural rarity, TabPFN matches or outperforms local classical models on all but the BRCA dataset.
On the Thyroid set, TabPFN ties or outperforms the best performing federated model in terms of AUC.
However, federated logistic regression performs worse than TabPFN and XGBoost on this set, while it is the best performer on the other datasets.
These findings show that TabPFN is a strong baseline for local learning at natural prevalence.

The \textbf{effect of disease prevalence} on TabPFN's relative performance is dependent on the dataset, and goes in both directions.
On the BRCA and Thyroid datasets, TabPFN looks better when outcome prevalence gets lower, eventually outperforming the best federated model at 2\% prevalence.
The increase in performance for local models at 10\% on BRCA is due to USA Midwest not being evaluated at 10\%, as its natural prevalence is below that number. 
On the Heart and Pima Diabetes datasets, TabPFN's relative performance drops as prevalence becomes lower, eventually being outperformed by local LR on Heart.
Local datasets drop in size when the prevalence is reduced, which is especially impactful on sites with high natural prevalence.
When a high-prevalence site is small, removing positives to reduce prevalence leaves only a handful of positive cases.
For example, the VA Long Beach site at 2\% rarity retains only one positive case in its training set. 
As a result, local training performance suffers while federation allows for more positive examples to enter model training.
TabPFN's performance is dependent on the information it can extract from local data. 
Meanwhile, federation matters most where data is scarce.

Pairwise tests at the pooled level indicate that TabPFN significantly outperforms federated XGBoost on the datasets where XGBoost is not the best performing model.
TabPFN however fails to significantly outperform federated logistic regression, which is especially relevant in settings where this federated model significantly outperforms its local counterpart (Pima Diabetes at 2\% $p=0.04$).
TabPFN however fails to significantly outperform federated logistic regression, which is especially relevant in settings where this federated model significantly outperforms its local counterpart (Pima Diabetes at 2\% $p=0.04$).

\paragraph{\textbf{Site-wise Results:}} Looking at site-wise results in ~\autoref{tab:auroc_all}, we observe that the best approach differs even within datasets, and prevalence changes affect sites within a dataset differently.
On the Heart dataset federation benefit is not equally dependent on prevalence for different sites, for example. 
Cleveland shows local logistic regression as the best performer at natural rarity, while at 2\% rarity federation benefit starts to come into play. 
Meanwhile, VA Long Beach shows federation benefit at both natural and 2\% prevalence (AUC: 0.727, 0.687), with TabPFN lagging further behind (AUC: 0.694, 0.544).

The BRCA set demonstrates that not all sites necessarily benefit from federation.
The smaller USA-West site has more to gain from federation compared to USA-Northeast, where TabPFN scores highest.
Additionally, the two examples on the BRCA set show TabPFN much less affected by prevalence levels than classical models.
Overall, these findings illustrate that TabPFN particularly performs well in settings where federation sees little gain, emphasizing that federation and TabPFN address different problems.

\paragraph{\textbf{Results with local data scarcity:}}
We also ran an additional experiment in which only local sites have reduced disease prevalence (without reducing outcome prevalence at partner sites), to simulate a federation participant that holds little data on its own compared to its partners.
\autoref{tab:pfn_v_partner_natural} shows that the Heart, BRCA and Pima Diabetes sets gain the most from federation compared to TabPFN, and on Heart federated LR significantly outperforms TabPFN at 2\% prevalence.
The significant negative differences for LR on the Thyroid set show that logistic regression is not a competitive model for this classification task, while federated XGBoost scores close to TabPFN on this set.

\begin{table}[]
    \centering
    \small
    \setlength{\tabcolsep}{4pt}
    \begin{tabular}{llrrr}
\hline
Dataset & Model & 2\% & 10\% & Natural \\
\hline
BRCA & LR & 0.083 & 0.018 & 0.056 \\
 & XGB & \textit{$-$0.001} & \textit{$-$0.025} & \textit{$-$0.019} \\
\hline
Heart & LR & 0.064* & 0.029 & 0.004 \\
 & XGB & 0.009 & \textit{$-$0.027} & \textit{$-$0.045}* \\
\hline
Pima Diabetes & LR & 0.075 & 0.050 & 0.013 \\
 & XGB & 0.042 & 0.009 & \textit{$-$0.021} \\
\hline
Thyroid & LR & \textit{$-$0.070}* & \textit{$-$0.090}* & \textit{$-$0.064}* \\
 & XGB & \textit{$-$0.003} & \textit{$-$0.005} & 0.000 \\
\hline
\end{tabular}
    \caption{Mean federated $-$ local TabPFN pairwise difference when only prevalence of local data is adjusted. Positive means federated model outperforms TabPFN. Score is size-weighted across sites within each repeat and fold. "*" indicates corrected resampled t-test $p<0.05$.}
    \label{tab:pfn_v_partner_natural}
    \vspace{-0.7cm}
\end{table}

\section{Conclusion}
Federated learning offers a way for different sites to collaboratively train a model without sharing their raw data with one another. This can be particularly useful in clinical low data and low prevalence settings. Since tabular foundation models like TabPFN are also widely believed to primarily work well in small data settings, we evaluated TabPFN against federated learning on different clinical datasets while simulating different prevalence and data scarcity settings. Our findings indicate that TabPFN often outperforms classical local models and also handles low prevalence better, but at the same time, we find that TabPFN fundamentally does not address the data scarcity issue that federated learning aims to address. In cases where data federation offers significant improvement over local models, TabPFN does not meet the performance of federated models. Overall, we conclude that while there are reasons to be excited about the development of tabular foundation models like TabPFN, data federations retain their importance by making use of additional data for learning and thus, do not lose relevance in the age of tabular foundation models.

\bibliographystyle{ACM-Reference-Format}
\bibliography{references}

@misc{yu2020salvaging,
  title={Salvaging Federated Learning by Local Adaptation}, 
  author={Tao Yu and Eugene Bagdasaryan and Vitaly Shmatikov},
  year={2022},
  eprint={2002.04758},
  archivePrefix={arXiv},
  primaryClass={cs.LG},
  url={https://arxiv.org/abs/2002.04758}, 
}

@misc{heart_disease_45,
  author       = {Janosi, Andras and Steinbrunn, William and Pfisterer, Matthias and Detrano, Robert},
  title        = {{Heart Disease}},
  year         = {1989},
  howpublished = {UCI Machine Learning Repository},
  note         = {{DOI}: https://doi.org/10.24432/C52P4X}
}

@misc{thyroid_disease_102,
  author       = {Quinlan, Ross},
  title        = {{Thyroid Disease}},
  year         = {1986},
  howpublished = {UCI Machine Learning Repository},
  note         = {{DOI}: https://doi.org/10.24432/C5D010}
}

@article{BRCA_2018,
	title = {An {Integrated} {TCGA} {Pan}-{Cancer} {Clinical} {Data} {Resource} to {Drive} {High}-{Quality} {Survival} {Outcome} {Analytics}},
	volume = {173},
	issn = {1097-4172},
	doi = {10.1016/j.cell.2018.02.052},
	language = {eng},
	number = {2},
	journal = {Cell},
	author = {Liu, Jianfang and Lichtenberg, Tara and Hoadley, Katherine A. and Poisson, Laila M. and Lazar, Alexander J. and Cherniack, Andrew D. and Kovatich, Albert J. and Benz, Christopher C. and Levine, Douglas A. and Lee, Adrian V. and Omberg, Larsson and Wolf, Denise M. and Shriver, Craig D. and Thorsson, Vesteinn and {Cancer Genome Atlas Research Network} and Hu, Hai},
	month = apr,
	year = {2018},
	pages = {400--416.e11},
}

@inproceedings{smith1988adap,
  author    = {Smith, Jack W. and Everhart, J. E. and Dickson, W. C. and Knowler, W. C. and Johannes, R. S.},
  title     = {Using the {ADAP} Learning Algorithm to Forecast the Onset of Diabetes Mellitus},
  booktitle = {Proceedings of the Symposium on Computer Applications and Medical Care},
  pages     = {261--265},
  year      = {1988},
  publisher = {IEEE Computer Society Press}
}

@misc{openml_diabetes_37,
  title        = {Diabetes (Pima Indians Diabetes Database), OpenML dataset ID 37},
  author       = {{National Institute of Diabetes and Digestive and Kidney Diseases}},
  howpublished = {OpenML},
  year         = 2014,
  url          = {https://www.openml.org/d/37},
  note         = {Accessed: 2026-11-16}
}

@article{hollmann_tabpfn_2025,
	title = {Accurate predictions on small data with a tabular foundation model},
	volume = {637},
	issn = {1476-4687},
	url = {https://doi.org/10.1038/s41586-024-08328-6},
	doi = {10.1038/s41586-024-08328-6},
	number = {8045},
	journal = {Nature},
	author = {Hollmann, Noah and Müller, Samuel and Purucker, Lennart and Krishnakumar, Arjun and Körfer, Max and Hoo, Shi Bin and Schirrmeister, Robin Tibor and Hutter, Frank},
	month = jan,
	year = {2025},
	pages = {319--326},
}

@inproceedings{hollmanntabpfn2023,
  title={TabPFN: A Transformer That Solves Small Tabular Classification Problems in a Second},
  author={Hollmann, Noah and M{\"u}ller, Samuel and Eggensperger, Katharina and Hutter, Frank},
  booktitle={International Conference on Learning Representations, 2023},
  year = 2023
}

@article{erickson2026tabarena,
  title={Tabarena: A living benchmark for machine learning on tabular data},
  author={Erickson, Nick and Purucker, Lennart and Tschalzev, Andrej and Holzm{\"u}ller, David and Desai, Prateek and Salinas, David and Hutter, Frank},
  journal={Advances in Neural Information Processing Systems},
  volume={38},
  year={2026}
}

@article{grinsztajn2026tabpfn,
  title={Tabpfn-3: Technical report},
  author={Grinsztajn, L{\'e}o and Fl{\"o}ge, Klemens and Key, Oscar and Birkel, Felix and Jund, Philipp and Roof, Brendan and Manium, Mihir and Hoo, Shi Bin and B{\"u}hler, Magnus and Garg, Anurag and others},
  journal={arXiv preprint arXiv:2605.13986},
  year={2026}
}

@article{li2020review,
  title={A review of applications in federated learning},
  author={Li, Li and Fan, Yuxi and Tse, Mike and Lin, Kuo-Yi},
  journal={Computers \& Industrial Engineering},
  volume={149},
  pages={106854},
  year={2020},
  publisher={Elsevier}
}

@article{suwer2026privacy,
  title={Privacy-by-design with federated learning will drive future rare disease research},
  author={S{\"u}wer, Simon and Ullah, Md Shihab and Probul, Niklas and Maier, Andreas and Baumbach, Jan},
  journal={Journal of neuromuscular diseases},
  volume={13},
  number={1},
  pages={6--19},
  year={2026},
  publisher={SAGE Publications, Sage UK: London, England}
}

@article{kairouz2021advances,
  title={Advances and open problems in federated learning},
  author={Kairouz, Peter and McMahan, H Brendan and Avent, Brendan and Bellet, Aur{\'e}lien and Bennis, Mehdi and Bhagoji, Arjun Nitin and Bonawitz, Kallista and Charles, Zachary and Cormode, Graham and Cummings, Rachel and others},
  journal={Foundations and trends{\textregistered} in machine learning},
  volume={14},
  number={1--2},
  pages={1--210},
  year={2021},
  publisher={Now Publishers, Inc.}
}

@article{zhao2024federated,
  title={Federated Learning Privacy: Attacks, Defenses, Applications, and Policy Landscape-A Survey},
  author={Zhao, Joshua C and Bagchi, Saurabh and Avestimehr, Salman and Chan, Kevin S and Chaterji, Somali and Dimitriadis, Dimitris and Li, Jiacheng and Li, Ninghui and Nourian, Arash and Roth, Holger R},
  journal={arXiv preprint arXiv:2405.03636},
  year={2024}
}

@misc{ye_evaluating_2026,
	title = {Evaluating {TabPFN} for {Mild} {Cognitive} {Impairment} to {Alzheimer}'s {Disease} {Conversion} in {Data} {Limited} {Settings}},
	url = {http://arxiv.org/abs/2604.27195},
	doi = {10.48550/arXiv.2604.27195},
	urldate = {2026-11-11},
	publisher = {arXiv},
	author = {Ye, Brad and Soykan, Bulent and Koksalmis, Gulsah Hancerliogullari and Huang, Hsin-Hsiung and Brattain, Laura J.},
	month = may,
	year = {2026},
	note = {arXiv:2604.27195 [cs.AI]
version: 2},
}

@article{wu_systematic_2026,
	title = {Systematic evaluation of machine learning models for clinical risk prediction on real-world hospital datasets},
	volume = {29},
	issn = {2589-0042},
	doi = {10.1016/j.isci.2026.115654},
	language = {eng},
	number = {5},
	journal = {iScience},
	author = {Wu, Qingwen and Qi, Ziyou and Li, Qingwei and Hao, Cuiping and Tang, Sujuan},
	month = may,
	year = {2026},
	pages = {115654},
}

@misc{mcmahan_communication-efficient_2023,
	title = {Communication-{Efficient} {Learning} of {Deep} {Networks} from {Decentralized} {Data}},
	url = {http://arxiv.org/abs/1602.05629},
	doi = {10.48550/arXiv.1602.05629},
	urldate = {2026-11-12},
	publisher = {arXiv},
	author = {McMahan, H. Brendan and Moore, Eider and Ramage, Daniel and Hampson, Seth and Arcas, Blaise Agüera y},
	month = jan,
	year = {2023},
	note = {arXiv:1602.05629 [cs.LG]},
}

@article{rieke_future_2020,
	title = {The future of digital health with federated learning},
	volume = {3},
	issn = {2398-6352},
	doi = {10.1038/s41746-020-00323-1},
	language = {eng},
	journal = {NPJ digital medicine},
	author = {Rieke, Nicola and Hancox, Jonny and Li, Wenqi and Milletarì, Fausto and Roth, Holger R. and Albarqouni, Shadi and Bakas, Spyridon and Galtier, Mathieu N. and Landman, Bennett A. and Maier-Hein, Klaus and Ourselin, Sébastien and Sheller, Micah and Summers, Ronald M. and Trask, Andrew and Xu, Daguang and Baust, Maximilian and Cardoso, M. Jorge},
	year = {2020},
	pages = {119},
}

@misc{kamp2023federated,
      title={Federated Learning from Small Datasets}, 
      author={Michael Kamp and Jonas Fischer and Jilles Vreeken},
      year={2023},
      eprint={2110.03469},
      archivePrefix={arXiv},
      primaryClass={cs.LG},
      url={https://arxiv.org/abs/2110.03469}, 
}

@article{nadeau_inference_2003,
	title = {Inference for the {Generalization} {Error}},
	volume = {52},
	issn = {1573-0565},
	url = {https://doi.org/10.1023/A:1024068626366},
	doi = {10.1023/A:1024068626366},
	language = {en},
	number = {3},
	urldate = {2026-11-16},
	journal = {Machine Learning},
	author = {Nadeau, Claude and Bengio, Yoshua},
	month = sep,
	year = {2003},
	pages = {239--281},
}

@inproceedings{bouckaert_evaluating_2004,
	address = {Berlin, Heidelberg},
	title = {Evaluating the {Replicability} of {Significance} {Tests} for {Comparing} {Learning} {Algorithms}},
	isbn = {978-3-540-24775-3},
	booktitle = {Advances in {Knowledge} {Discovery} and {Data} {Mining}},
	publisher = {Springer Berlin Heidelberg},
	author = {Bouckaert, Remco R. and Frank, Eibe},
	editor = {Dai, Honghua and Srikant, Ramakrishnan and Zhang, Chengqi},
	year = {2004},
	pages = {3--12},
}

\end{document}